\documentclass[pdflatex,sn-mathphys-num]{sn-jnl}% Math and Physical Sciences Numbered Reference Style
\usepackage{graphicx}%
\usepackage{multirow}%
\usepackage{amsmath,amssymb,amsfonts}%
\usepackage{amsthm}%
\usepackage{mathrsfs}%
\usepackage[title]{appendix}%
\usepackage{xcolor}%
\usepackage{textcomp}%
\usepackage{manyfoot}%
\usepackage{booktabs}%
\usepackage{algorithm}%
\usepackage{algorithmicx}%
\usepackage{algpseudocode}%
\usepackage{listings}%
\theoremstyle{thmstyleone}%
\theoremstyle{thmstyletwo}%

\theoremstyle{thmstylethree}%

\begin{document}
%\linenumbers
\nocite{*}
\title{TBDM: Temporal Boundary Distillation Module for Surgical Gesture Segmentation}


\author*[1]{\fnm{\small Ezem Sura} \sur{\small Ekmekci}}\email{ezem-sure.ekmekci@inria.fr}
\author*[1,2]{\fnm{\small Sebastien} \sur{\small Frey}}\email{frey.s@chu-nice.fr}
\author[1]{\fnm{\small Snehashis} \sur{\small Majhi}}%\email{iiiauthor@gmail.com}
\author[1]{\fnm{\small Khodor} \sur{\small Hamadi}}%\email{iiiauthor@gmail.com}
\author[1]{\fnm{\small Hervé} \sur{\small Delingette}}%\email{iiiauthor@gmail.com}
\author[3]{\fnm{\small Wen} \sur{\small Wei}}%\email{iiiauthor@gmail.com}
\author[2]{\fnm{\small Matthieu} \sur{\small Durand}}%\email{iiiauthor@gmail.com}
\author[3]{\fnm{\small Pierre} \sur{\small Berthet-Rayne}}%\email{iiiauthor@gmail.com}
\author[1]{\fnm{\small Francois} \sur{\small Bremond}}%\email{iiiauthor@gmail.com}
\author[1]{\fnm{\small Nicholas} \sur{\small Ayache}}%\email{iiiauthor@gmail.com}

\affil[1]{\orgname{\small Université Côte d’Azur, Inria}, \city{\small Sophia-Antipolis}, \country{\small France}}

\affil[2]{\orgname{\small CHU Nice}, \city{\small Nice}, \country{\small France}}

\affil[3]{\orgname{\small Caranx Medical}, \city{\small Nice}, \country{\small France}}

\abstract{\textbf{Purpose:} Achieving fine-grained understanding of surgical gestures remains a fundamental challenge in computer vision, due to the subtle and temporally overlapping nature of surgical motions. Gesture boundaries, where transitions between surgical actions occur, present challenges for precise temporal localization. We propose a temporal boundary analysis framework that improves overall surgical gesture segmentation by explicitly modeling transitions between actions. While most existing methods rely on both RGB and kinematic data, our approach operates on RGB-only video, without requiring additional annotations or computational overhead at inference.

 \textbf{Methods:}  We introduce a Temporal Boundary Distillation Module (TBDM) that leverages privileged information during training to learn boundary-aware features. TBDM employs cross-attention between class-present and class-absent temporal regions derived from ground-truth annotations, explicitly encoding transition information. A lightweight projection layer learns boundary-aware features through knowledge distillation from TBDM, supervised by classification and distillation loss (MSE). At inference, only the trained projection layer is required, resulting in no additional computational cost.

 \textbf{Results:} We evaluated TBDM on CholecT50 and RARP-45 surgical datasets. TBDM consistently improved baseline models across all metrics, achieving up to +8.5 edit score improvement on CholecT50. On RARP-45, our approach achieved state-of-the-art edit score (81.4) and F1@50 (77.9), demonstrating effectiveness across different architectures and datasets.

 \textbf{Conclusion:} TBDM provides a generalized, plug-and-play framework for fine-grained surgical gesture segmentation, using RGB-only data. By explicitly modeling temporal boundaries, it achieves consistent improvement across multiple architectures and surgical datasets without increasing inference complexity. Code is publicly available at \url{https://github.com/ezemsuraekmekci/TBDM-Surgical-Gesture-Segmentation}.}




\maketitle

\noindent\textbf{Acknowledgements.}
This work has been supported by the French government, through the 3IA Cote d’Azur Investments in the project managed by the National Research Agency (ANR) with the reference number ANR-23-IACL-0001.Further support was provided with computer resources by GENCI at CINES/IDRIS thanks to the grant 2025- A0180315107 on the supercomputer Jean Zay’s V100/A100 Partition.

\section{Introduction}\label{sec1}
Temporal action segmentation in surgical videos aims to densely classify each frame into semantic action categories, providing fine-grained understanding essential for objective skill assessment, workflow optimization, and context-aware intraoperative assistance. Accurate temporal modeling of surgical gestures supports real-time guidance and post-operative analysis, ultimately contributing to improved surgical performance and patient safety. Despite progress with temporal convolutional networks and transformer architectures, precise temporal localization at action boundaries remains challenging, with models exhibiting reduced confidence and frequent over-segmentation at transition points.

\noindent\textbf{The Boundary Problem.}  Action boundaries are inherently challenging for several reasons: they represent only a small fraction of frames while being critical for segmentation; transition regions contain ambiguous motion patterns where adjacent actions overlap; and boundary frames suffer from annotation ambiguity. This manifests as over-segmentation errors (incorrectly fragmenting continuous actions) and under-segmentation errors (erroneously merging distinct actions).

\noindent\textbf{Prior Approaches.} Recent work has addressed boundaries through dedicated architectures and data augmentation. ASRF \cite{ishikawa2021alleviating} proposed a Boundary Regression Branch predicting class-agnostic boundaries to refine predictions, but this incurs inference-time computational cost. VideoCutMix \cite{baby2024videocutmix} generated pseudo-boundaries through flow-consistent frame replacement during training. Parallel research explored multimodal fusion: ASPNet \cite{vanamsterdam2023aspnet} demonstrated that integrating RGB with robot kinematics or optical flow through shared-private feature disentanglement significantly enhances segmentation. However, synchronized multimodal data are often unavailable, proprietary, or costly in real-world surgical settings, creating a need for robust RGB-only methods.

\noindent\textbf{Our Approach.} We propose TBDM, a framework that explicitly models action boundaries through knowledge distillation using exclusively RGB features. Unlike ASRF's inference-time boundary regression, TBDM distills boundary-aware knowledge during training into a lightweight projection layer, eliminating test-time overhead. Unlike data augmentation approaches, TBDM incorporates boundary modeling directly into the architecture through boundary blocks. While ASPNet requires multimodal data, TBDM achieves competitive or superior performance using only RGB features. Our key insight: boundary information can be captured class-specifically during training using cross-attention between temporal regions where each action is present versus absent, then distilled into a compact representation usable at inference without explicit boundary annotations or auxiliary modalities.

\noindent\textbf{Contributions.} Our main contributions are:
\begin{itemize}
    \item A novel knowledge distillation framework modeling class-specific boundaries through cross-attention between class-present and class-absent regions, distilled into a lightweight projection layer.
    
    \item State-of-the-art results on RARP-45 using RGB-only video, outperforming multimodal approaches (ASPNet) requiring kinematic or optical flow data.
    
    \item Architecture-agnostic design with consistent improvements across multiple models (MS-TCN++, ASFormer, FACT) and datasets (RARP-45, CholecT50).
\end{itemize}

\section{Proposed Methodology}\label{sec2}

\begin{figure}[t]
  \centering
  \scalebox{0.9}{
  \includegraphics[width=\textwidth]{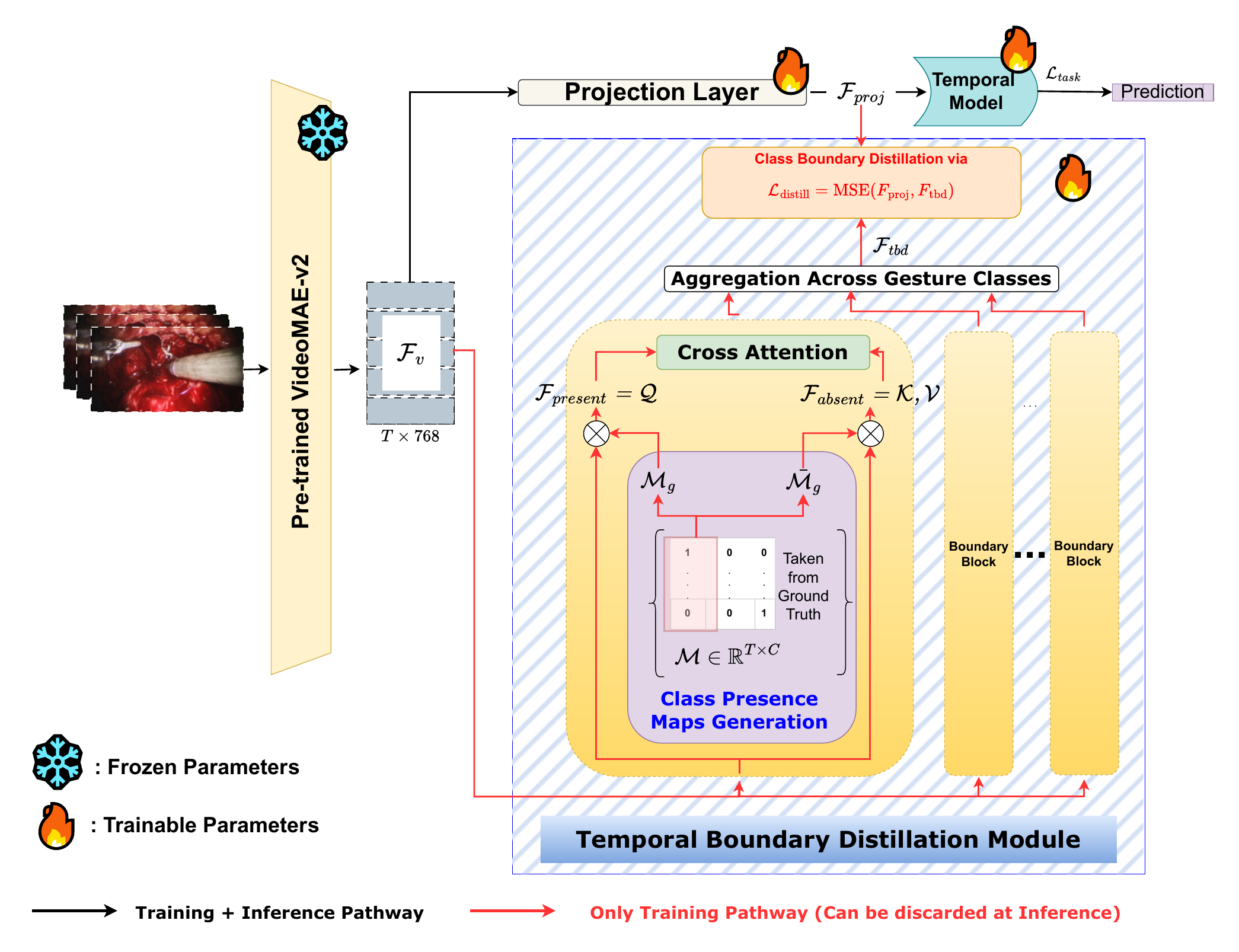} }
  \caption{Overview of TBDM framework for Surgical Gesture Segmentation. During training, the boundary blocks generate boundary-aware features to guide the projection layer. During inference, only the trained projection layer is used, adding no extra cost, while achieving significant boundary precision in segmentation.}
  \label{overall-arch}
\end{figure}

In this section, we propose the \textbf{Temporal Boundary Distillation Module (TBDM)}, a framework that explicitly models gesture transitions by contrasting class-present and class-absent temporal regions during training. TBDM captures the representational shift that occurs at transition frames and distills this boundary awareness into a lightweight projection layer. Once trained, the system retains only this projection layer at inference, ensuring \textbf{minimum additional computational cost} compared to standard RGB-based temporal models. As illustrated in Fig.~\ref{overall-arch}, the proposed framework integrates seamlessly with any temporal segmentation architecture, including MS-TCN++, ASFormer, and FACT, serving as a pre-encoder module that enriches temporal representations with boundary sensitivity.

\subsection{Feature Extraction Backbone}
We employ VideoMAEv2 \cite{wang2023videomae} as visual feature extractor for its strong temporal reasoning capability. Surgical videos are sampled as overlapping 16-frame clips (stride 4) for dense temporal coverage. Each clip's patch-level embeddings are globally averaged to form a 768-dimensional descriptor distributed across its frames. Overlapping windows are fused via weighted 
averaging, assigning higher weights to frames near clip centers for temporal smoothness. The sequence is normalized to produce $\mathbf{F}_v \in \mathbb{R}^{T \times D}$, $D=768$, requiring only RGB video—no optical flow, kinematics, or auxiliary data.

\subsection{Class Presence Maps Generation}
During training, TBDM leverages \textbf{class-presence maps} that provide privileged supervision derived from ground-truth gesture annotations. These maps indicate which gesture class is active at each frame and are defined as
\[
M \in \mathbb{R}^{T \times C}, \quad
M(t,c) =
\begin{cases}
1, & \text{if class } c \text{ is active at frame } t,\\
0, & \text{otherwise.}
\end{cases}
\]
Here $C$ denotes the number of gesture classes. Such maps do not introduce new annotations; they are derived directly from existing labels, but allow the model to explicitly contrast temporal segments where a gesture is present versus absent. This distinction is crucial: frames near transitions often share mixed characteristics of adjacent gestures, and modeling these interactions directly equips the network with an inductive bias toward \textit{boundary awareness}.  

\subsection{Temporal Boundary Distillation Module (TBDM)}
The \textbf{Temporal Boundary Distillation Module} forms the core of our approach. Its goal is to explicitly model the temporal relationships between active and inactive gesture regions through a cross-attention mechanism. Unlike self-attention that captures internal consistency, cross-attention exposes discrepancies between adjacent gestures—precisely where boundary ambiguity arises.

\paragraph{(a) Class-Specific Masking.}
For each gesture class $g \in \{1, \ldots, C\}$, we extract binary masks  
\[
M_g = M[:, g], \quad \bar{M}_g = 1 - M_g,
\]
which partition the temporal sequence into class-present and class-absent regions. These masks are used to isolate the corresponding feature subsets:
\[
F_{\text{present}} = F_v \odot M_g, \qquad
F_{\text{absent}} = F_v \odot \bar{M}_g,
\]
where $\odot$ denotes elementwise multiplication. Intuitively, $F_{present}$ encodes intra-class temporal coherence, whereas $F_{absent}$ captures contextual features from all frames where the gesture is absent. The cross-attention mechanism enables the model to focus on the most relevant context, particularly neighboring gestures at transition boundaries.

\paragraph{(b) Cross-Attention for Boundary Encoding.}
Each gesture-specific \textbf{Boundary Block} performs multi-head cross-attention between these two feature sets:
\[
F_{\text{tbd}}^{g} = \text{CrossAttn}(Q = F_{\text{present}}, K = F_{\text{absent}}, V = F_{\text{absent}}),
\]
implemented with 8 attention heads, embedding dimension 256, and dropout 0.1. This mechanism allows the model to compare gesture-specific features with their surrounding temporal context. Frames deep within a gesture segment yield low cross-attention responses, whereas frames near boundaries attend strongly to both present and absent regions, implicitly encoding the transition. The resulting attention pattern behaves as a \textit{soft boundary detector}, highlighting regions of representational overlap between consecutive gestures.

\paragraph{(c) Aggregation Across Gesture Classes.}
All $C$ Boundary Blocks operate in parallel, each generating a boundary representation $F_{\text{tbd}}^{g} \in \mathbb{R}^{T \times D}$. Their outputs are averaged to form a unified, class-agnostic boundary embedding:
\[
F_{\text{tbd}} = \frac{1}{C} \sum_{g=1}^{C} F_{\text{tbd}}^{g}.
\]
This aggregated tensor encodes the boundary dynamics across all gesture categories and serves as the \textit{teacher signal} for the projection layer during knowledge distillation.

Equal-weight averaging naturally mitigates issues from underrepresented classes. Rare gestures with few frames contribute proportionally less to the averaged representation, while frequent gestures dominate. Combined with 
dual supervision from both $\mathcal{L}_{\text{task}}$ and $\mathcal{L}_{\text{distill}}$, 
this prevents over-reliance on potentially unstable boundary signals from rare classes.

\subsection{Boundary-Aware Projection Layer}
The \textbf{Projection Layer} acts as a lightweight adapter that learns to reproduce TBDM’s boundary-aware representations directly from RGB features, without requiring privileged supervision. It comprises a single linear transformation ($\mathbb{R}^{768 \to 768}$) followed by Layer Normalization and a ReLU activation. The transformation yields:
\[
F_{\text{proj}} = \text{Projection}(F_v).
\]
During training, the projection layer receives gradients from two complementary objectives: (1) the temporal model’s task-specific segmentation loss that ensures discriminative class predictions, and (2) a distillation loss that minimizes the discrepancy between $F_{\text{proj}}$ and the boundary-aware embedding $F_{\text{tbd}}$:
\[
\mathcal{L}_{\text{distill}} = \text{MSE}(F_{\text{proj}}, F_{\text{tbd}}).
\]
Through this dual supervision, the projection layer learns to encode temporal sensitivity and boundary semantics within a compact representation. At inference, TBDM and class-presence maps are discarded, and only this projection layer remains, providing boundary-enriched features to the temporal model with no additional computational overhead.

\subsection{Training Objective}
The overall training objective integrates the temporal model’s task-specific loss with the boundary-distillation term, $\mathcal{L}_{\text{total}} = \mathcal{L}_{\text{task}} + \lambda \cdot \mathcal{L}_{\text{distill}}$, where $\lambda$ balances the two components.  

\paragraph{Task-Specific Loss ($\mathcal{L}_{\text{task}}$).}
For \textbf{MS-TCN++} and \textbf{ASFormer}, we follow prior works and adopt a cross-entropy loss with temporal smoothness regularization,
$\mathcal{L}_{\text{task}} = \text{CE}(\text{predictions}, \text{labels}) + 0.15 \cdot \mathcal{L}_{\text{smooth}}$,
where $\mathcal{L}_{\text{smooth}} = \text{MSE}(\log p_t, \log p_{t+1})$ penalizes abrupt frame-wise variations to encourage temporal consistency. The weight 0.15 follows the original MS-TCN++~\cite{li2023mstcn} and ASFormer~\cite{yi2021asformer} settings.  
For \textbf{FACT}, we employ the frame-action matching loss introduced in its original paper~\cite{lu2024fact}, averaged across all $N$ temporal blocks, $\mathcal{L}_{\text{task}} = \frac{1}{N} \sum_{b=1}^{N} \mathcal{L}_{\text{block}}$. This ensures compatibility across architectures while preserving their inherent training dynamics.  

\paragraph{Distillation Loss ($\mathcal{L}_{\text{distill}}$).}
Boundary-aware knowledge is transferred via mean squared error between the projection layer output and TBDM features 
$\mathcal{L}_{\text{distill}} = \text{MSE}(F_{\text{proj}}, F_{\text{tbd}})$. We set $\lambda = 0.3$ to balance the two objectives, ensuring that the projection layer learns features that are simultaneously discriminative for classification and sensitive to temporal transitions. Empirically, this weighting stabilizes optimization—excessive distillation can constrain learning, while insufficient supervision limits boundary awareness.

\subsection{Inference and Computational Efficiency}
After training, TBDM and auxiliary components are removed, leaving only the 
lightweight projection layer with the temporal backbone. The projection layer 
introduces minimal overhead (Table~\ref{tab1}: 7\% for ASFormer, 33\% for 
MS-TCN) from a single linear transformation, far less than methods like ASRF 
\cite{ishikawa2021alleviating} that add boundary regression branches at inference. Despite this minimal cost, the learned projection encodes boundary priors distilled during training, producing embeddings with sharper temporal gradients at transitions and smoother predictions within segments, reducing 
over-segmentation and under-segmentation errors.

\section{Experiments}\label{sec3}

\subsection{Datasets}

\begin{figure}[h]
  \centering
  \includegraphics[width=0.6\textwidth]{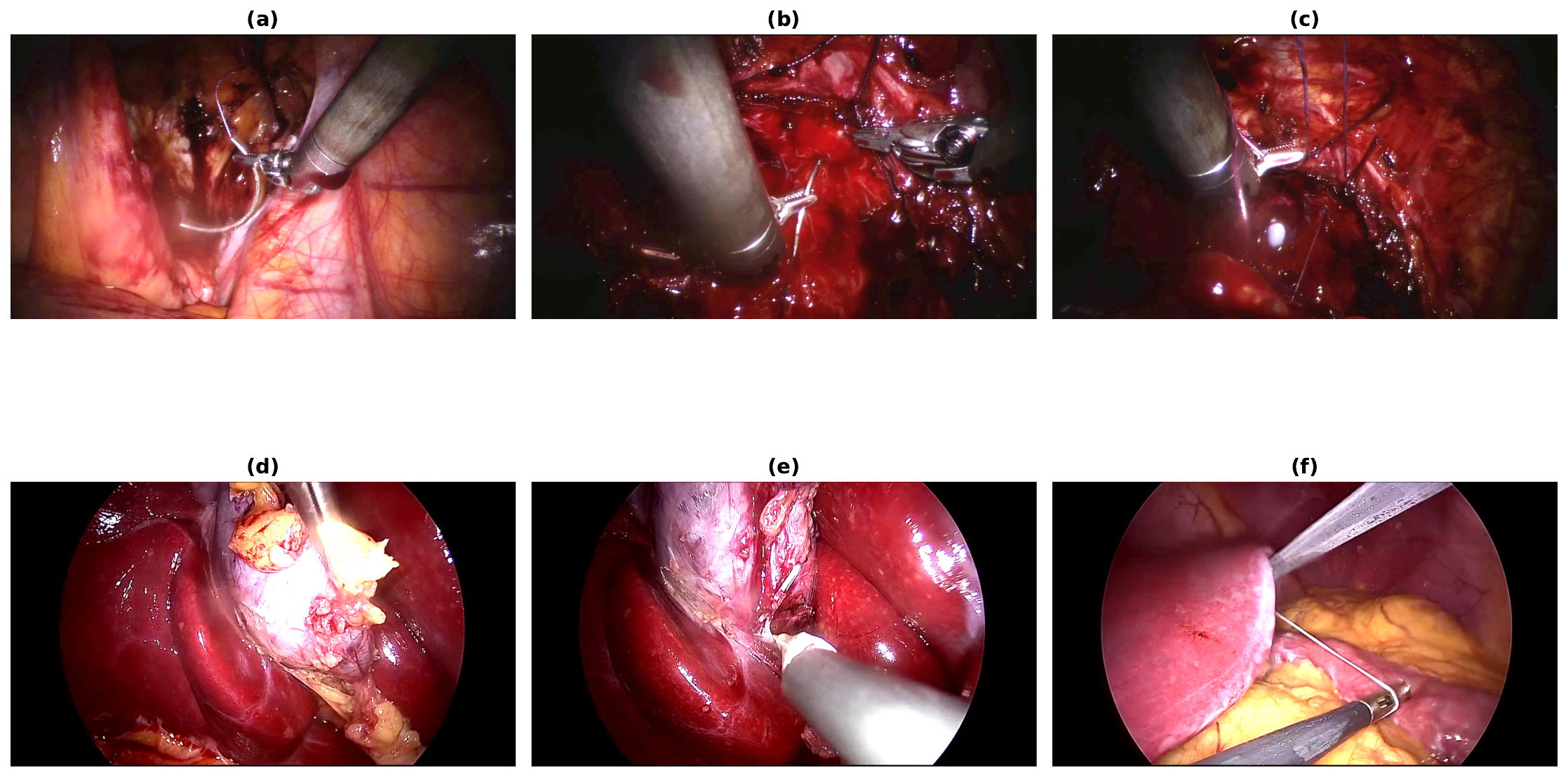} 
  \caption{Representative frames from RARP-45 (a-c) and CholecT50 (d-f) datasets. RARP-45 shows the three most frequent surgical gestures: positioning the needle tip, picking up the needle, and pushing the needle through tissue. CholecT50 displays retract, dissect, and grasp actions.}
  \label{dataset_samples}
\end{figure}

\noindent\textbf{RARP-45 \cite{vanamsterdam2022gesture}}  contains 45 endoscopic videos of Robot-Assisted Radical Prostatectomy performed by eight surgeons using a da Vinci Si Surgical System. Videos focus on dorsal vascular complex suturing, annotated for 8 frame-level gestures: G1:Picking-up needle, G2:Positioning needle tip, G3:Pushing needle through tissue, G4:Pulling needle out, G5:Tying a knot, G6:Cutting the suture, G7:Returning/dropping needle, G0:Other. Videos are downsampled from 60 fps to 10 fps.

\noindent\textbf{CholecT50 \cite{nwoye2022rendezvous}} consists of 50 endoscopic videos of laparoscopic cholecystectomy procedures (45 from Cholec80, 5 from Cholec120). We utilize only verb annotations for temporal segmentation. The dataset contains 10 verb classes: grasp, retract, dissect, coagulate, clip, cut, aspirate, irrigate, pack, and null verb. Videos are sampled at 1 fps.

\subsection{Experimental Setup}
\noindent\textbf{Baseline Models.} 
We evaluate TBDM with three temporal models selected for: (1) relevance to 
RARP-45 state-of-the-art (ASFormer backs ASPNet \cite{vanamsterdam2023aspnet}, 
MS-TCN++ backs ASRF \cite{ishikawa2021alleviating} and MA-TCN 
\cite{vanamsterdam2022gesture}), (2) architectural diversity, and (3) recency 
(FACT from CVPR 2024 \cite{lu2024fact}). The selected models span distinct 
temporal modeling paradigms: MS-TCN++ (dilated convolutions), ASFormer 
(sliding-window self-attention), and FACT (frame-action cross-attention), 
demonstrating TBDM's architecture-agnostic effectiveness across convolutional 
and transformer-based approaches.

\noindent\textbf{Data Splits.} 
CholecT50 uses official 5-fold cross-validation splits \cite{nwoye2022data}. RARP-45 uses the official train/test split with three random seeds.

\noindent\textbf{Evaluation Metrics.}
Frame Accuracy (Acc) measures percentage of correctly classified frames. Edit score \cite{levenshtein1966binary} computes normalized Levenshtein distance between predicted and ground truth segments. F1@\{10,25,50\} \cite{csurka2013evaluation} 
are frame-wise F1-scores at different IoU thresholds (10\%, 25\%, 50\%).

\noindent\textbf{Implementation Details.} 
All models trained on NVIDIA H100 GPUs using PyTorch 2.5, batch size 1, Adam 
optimizer, and $\lambda = 0.3$. Inference timing (Table~\ref{tab1}) measured on NVIDIA A100 GPUs. MS-TCN++ and ASFormer use learning rates $5 \times 10^{-4}$ (base) and $10^{-3}$ (TBDM/projection), \texttt{ReduceLROnPlateau} scheduler (patience=5, factor=0.3), weight decay $1 \times 10^{-5}$, gradient clipping (max norm 1.0). Training: 50 epochs for CholecT50, 40 epochs for RARP-45. TBDM instantiates $C$ boundary blocks ($C=8$ for RARP-45, $C=10$ for 
CholecT50) with 8-head cross-attention (dimension 256, dropout 0.1); projection layer uses linear transformation with layer normalization and ReLU. FACT follows standard Breakfast configuration from the original paper. 

\subsection{Results}
\subsubsection{Results on RARP-45}
\noindent\textbf{Evaluation Protocol.} RARP-45's test set is not publicly available, but RARP-50 \cite{psychogyios2024sar} provides a public test split of 10 videos (9 overlap with RARP-45). We evaluate by leaving out one video at a time, computing metrics on the remaining 9 videos, repeating 10 times, and averaging. To demonstrate robustness on this small test set, we train with three different random seeds and report mean ± standard deviation.

\begin{table}[h]
\caption{Comparison with State-of-the-Art on RARP-45}\label{tab1}%
\begin{tabular}{@{}lllllll@{}}
\toprule
\bf Method & \bf  Acc  & \bf  Edit & \bf F1@10 & \bf F1@25  & \bf F1@50 & \bf FPS \\
\midrule
MA-TCN \cite{vanamsterdam2022gesture} & 80.9 & 79.6 & 83.7 & - & -  & - \\
ASPNet \cite{vanamsterdam2023aspnet} & 82.7 & 79.8 & \textbf{86.7} & 84.0 & 74.8 & -\\
\midrule
ASRF \cite{ishikawa2021alleviating} &  76.9±0.68 & 76.82±0.72 & 81.45±0.28 &78.95±0.43 & 68.94±1.34 & 33,719 \\
MS-TCN \cite{li2023mstcn} &80.24±0.9 & 74.05±1.7& 81.03±0.64 & 78.8±0.8 & 68.90±2.47 & 95,068 \\
ASFormer \cite{yi2021asformer} &81.2±0.64 & 80.8±1.3 & 85.9±0.8 & 83.8±0.7 & 74.9±1.2 & 4893  \\
\midrule
MS-TCN+TBDM  & 80.06±0.72 & 74.48±2.04 & 81.45±1.61 & 79.07±1.36 & 69.40±1.50 & 64,016 \\
ASFormer+TBDM & \textbf{82.9±0.3} & \textbf{81.4±1.5} & \textbf{86.7±0.8} & \textbf{84.5±0.6} & \textbf{77.9±0.7} & 4565 \\
\botrule
\end{tabular}
\end{table}

ASFormer+TBDM achieves state-of-the-art results on RARP-45 (Table~\ref{tab1}), outperforming multimodal ASPNet (Edit: +1.6, F1@50: +3.1) and explicit boundary modeling method ASRF (Edit: +4.58, F1@50: +8.96) while using only RGB video. The substantial F1@50 improvements directly validate TBDM's boundary refinement effectiveness, as this metric requires precise temporal localization (50\% IoU threshold). MS-TCN+TBDM shows consistent improvements (F1@50: +0.50), confirming architecture-agnostic effectiveness. Inference overhead is minimal (7\% for ASFormer: 4,893 $\rightarrow$ 4,565 FPS), with timing measured on temporal models only (VideoMAEv2 features pre-extracted).
Boundary-specific analysis within $\pm$10 frame windows around transitions shows +2.13\% mean accuracy improvement, with 9/10 videos improved (Appendix B). While 34\% of transitions improve versus 28.4\% that degrade, failures concentrate in rare gestures ($<$10\% training frequency), as detailed in Appendix D.
Figure~\ref{vid_45} illustrates this improvement at gesture 
transitions, where TBDM reduces boundary errors compared to baseline ASFormer. See supplementary video for full sequence visualization and supplementary materials for additional transition examples.

\begin{figure}[h] 
  \centering
  \includegraphics[width=0.9\textwidth]{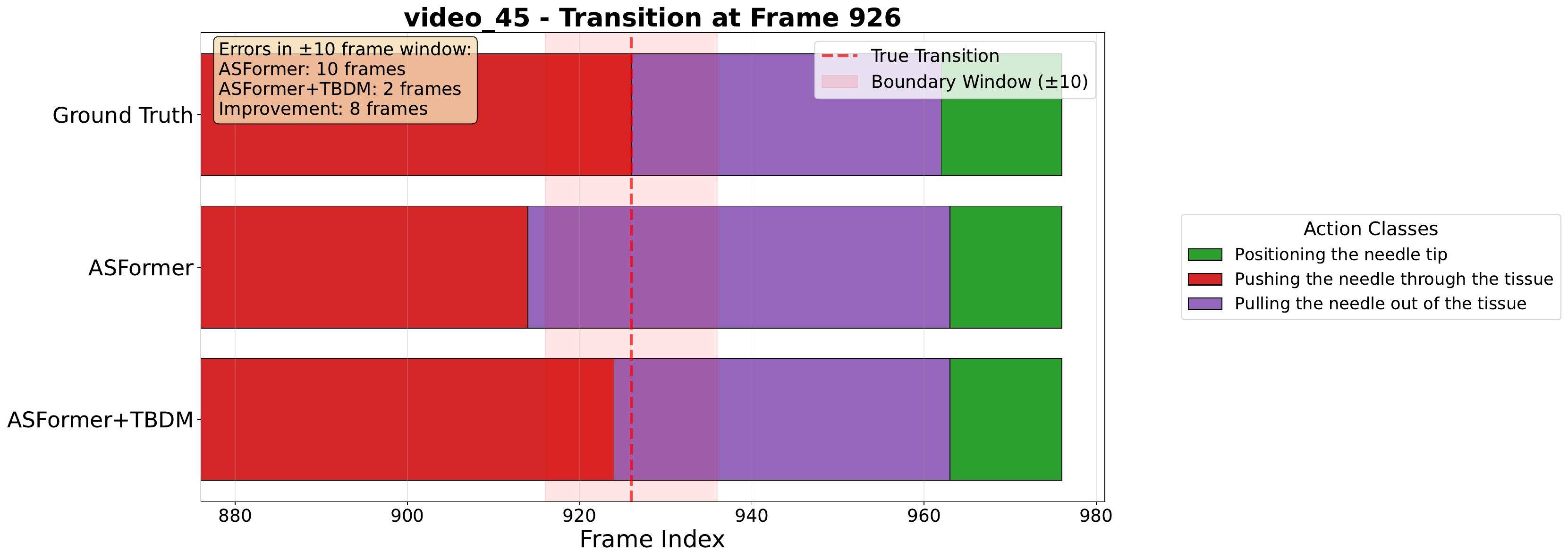} 
  \caption{Qualitative boundary comparison at frame 926 in video 45. TBDM reduces prediction errors from 10 to 2 frames within the ±10 frame boundary window, demonstrating improved temporal localization at the pushing→pulling transition.}
  \label{vid_45}
\end{figure}

\subsubsection{Results on CholecT50}
\noindent\textbf{Evaluation Protocol.} We conduct 5-fold cross-validation following the official splits and report mean ± standard deviation across folds. CholecT50 contains multi-label triplet annotations. Following standard temporal action segmentation formulation (single-label per frame), we extract the verb from the first triplet when multiple annotations exist. This conversion is applied consistently across all models, ensuring fair comparison.

\begin{table}[h]
\caption{TBDM Performance across Different Architectures on CholecT50}\label{tab2}%
\begin{tabular}{@{}llllll@{}}
\toprule
\bf Method & \bf Acc  & \bf Edit & \bf F1@10 & \bf F1@25 & \bf F1@50\\
\midrule
MS-TCN \cite{li2023mstcn} & 65.9±4.85 & 45.3±4.26 & 30.9±3.15 & 24.0±2.91 & 11.8±1.78 \\
MS-TCN+TBDM (ours) & \textbf{68.0±6.1} & \textbf{47.7±4.77} & \textbf{33.5±3.83} & \textbf{26.5±3.23} & \textbf{13.5±1.7} \\
\midrule
ASFormer \cite{yi2021asformer} & 63.1±6.01 & 41.3±5.22 & 33.0±2.82 & 26.9±2.50 & 14.8±1.80\\
ASFormer+TBDM (ours) & \textbf{67.6±5.23} & \textbf{49.8±5.22} & \textbf{36.9±2.53} & \textbf{29.6±2.38} & \textbf{17.2±1.80}\\
\midrule
FACT \cite{lu2024fact} & 68.2±5.6 & 30.8±5.5 & 28.3±3.7 & 23.6±3.3 & 13.6±1.9\\
FACT+TBDM (ours)  & \textbf{69.9±6.2} & \textbf{32.2±4.5} & \textbf{29.1±4.3} & \textbf{24.6±3.8} & \textbf{14.8±3.0}\\
\midrule
Avg. Improvements & \textbf{+2.8} & \textbf{+4.4} & \textbf{+2.8} & \textbf{+2.5} & \textbf{+1.8} \\
\botrule
\end{tabular}
\footnotetext{Values represent mean ± std across 5 folds. Average improvement computed across all three architectures.}
\end{table}

TBDM consistently improves performance across all three temporal architectures and all evaluation metrics. Notably, TBDM achieves substantial improvements in Edit score, particularly for ASFormer (+8.5 points), demonstrating its effectiveness at improving segment-level temporal coherence. Improvement magnitude varies by architecture, revealing architectural synergy patterns. ASFormer benefits most (+8.5 edit score), indicating strong compatibility between TBDM's boundary-aware features and sliding-window self-attention. MS-TCN++'s convolutional architecture gains substantially (+2.4) due to its lack of explicit boundary modeling, while FACT shows modest gains (+1.4) as its frame-action cross-attention already incorporates sophisticated temporal reasoning. This pattern shows TBDM provides greatest benefit to architectures lacking built-in cross-attention for temporal alignment. However, consistent improvements across convolutional, self-attention, and cross-attention paradigms demonstrate TBDM's architecture-agnostic nature as a plug-and-play module.

The larger improvement on CholecT50 (+4.4 edit score) compared to RARP-45 (+1.6) may be attributed to: (1) 1fps sampling, making each frame more temporally significant, thus amplifying boundary-aware features' impact; and (2) more diverse surgical actions benefiting from class-specific boundary modeling.

\subsection{Ablation Studies}
We conduct ablation studies on RARP-45 using ASFormer (single random seed for efficiency).

\noindent\textbf{Projection Layer Architecture.}  
We assess three variants: simple linear (single transformation with normalization and ReLU), multi-linear (stacked), and transformer (self-attention). The simple linear layer performs best, surpassing multi-linear by 2.24\% and transformer 
by 4.14\% in Edit score. This occurs because: (1) TBDM's boundary blocks already provide sophisticated features, requiring only alignment; (2) limited training data (45-50 videos) makes complex architectures prone to overfitting; (3) lightweight design optimizes more stably under dual supervision.

\noindent\textbf{Number of Gesture Classes.} 
TBDM creates one boundary block per gesture class. We investigate whether fewer blocks focusing on frequent gestures maintain performance while reducing 
complexity. Testing 1, 2, 4, and all 8 classes (selected by frequency, 
Table~\ref{tab:ablation}) shows that using all gesture classes achieves optimal performance (Edit: 81.73, F1@50: 78.53). Despite challenges with rare gesture boundaries (Appendix D), including all classes provides net benefit, with performance consistently improving as more gestures are added. For per-class performance breakdown, see Appendix E.

\begin{table}[h]
\centering
\caption{Ablation studies on gesture class coverage and projection layer design.}
\label{tab:ablation}
\begin{tabular*}{\linewidth}{@{\extracolsep\fill}lccccc}
\toprule
\bf Setting & \bf Classes/Type & \bf Coverage / Parameters & \bf Acc & \bf F1@10 & \bf Edit \\
\midrule
\textit{Gesture Class} & \textit{Classes} & \textit{Coverage} & & & \\
\midrule
Gesture classes & G2            & 26.98\%   & 80.40 & 83.19 & 77.0 \\
Gesture classes & G2, G3         & 51.94\%   & 80.54 & 84.28 & 79.73 \\
Gesture classes & G2, G3, G4, G1   & 86.83\%  & 80.66 & 84.30 & 80.35 \\
Gesture classes & All          & 100\%    & \textbf{82.52} & \textbf{87.33} & \textbf{81.73} \\
\midrule
\textit{Projection Layer} & \textit{Type} & \textit{Parameters}$^*$ & & & \\
\midrule
Projection layer & Multi linear layer  & 20,735,264 & 82.28 & 84.95  & 79.49 \\
Projection layer & Transformer         & 24,673,568 & 75.57 &  82.0 & 77.59 \\
Projection layer & Simple linear layer & 20,538,656 & \textbf{82.52} & \textbf{87.33} & \textbf{81.73} \\
\botrule
\end{tabular*}
\footnotesize{$^*$Parameter count includes ASFormer baseline parameters plus projection layer parameters.}
\end{table}

\noindent\textbf{Loss Components.}
We train the projection layer with: (1) $\mathcal{L}_{\text{task}}$ only ($\lambda=0$), (2) $\mathcal{L}_{\text{distill}}$ only, or (3) both (TBDM). Table~\ref{tab:ablation_loss} reveals $\mathcal{L}_{\text{distill}}$ alone fails dramatically (62.58\% accuracy), proving boundary learning requires task supervision for discriminative features. $\mathcal{L}_{\text{task}}$ achieves strong accuracy (82.91\%) but suboptimal boundary metrics (80.28 edit). TBDM maintains comparable accuracy (82.52\%, -0.39) trading minimal frame-wise performance for substantial boundary improvements (+1.45 edit, +0.48 F1@50 over $\mathcal{L}_{\text{task}}$).

\begin{table}[t]
\centering
\caption{Ablation study on loss components (RARP-45).}
\label{tab:ablation_loss}
\small  % Makes text smaller to save space
\begin{tabular}{lccc}
\toprule
Method & Acc  & Edit & F1@50  \\
\midrule
$L_{task}$ only     & \textbf{82.91}$\pm$0.77 & 80.28$\pm$1.10 & 78.05$\pm$1.28 \\
$L_{distill}$ only  & 62.58$\pm$1.34 & 72.27$\pm$1.04 & 49.55$\pm$2.00 \\
TBDM (full)     & 82.52$\pm$0.89 & \textbf{81.73}$\pm$1.16 & \textbf{78.53}$\pm$1.47 \\
\bottomrule
\end{tabular}
\end{table}

\noindent\textbf{Distillation Weight $\lambda$.}
We selected $\lambda=0.3$ to prioritize boundary precision (F1@50: 78.53), 
TBDM's core contribution and the most boundary-sensitive metric. Ablation 
experiments with $\lambda \in \{0.3, 0.5, 0.7\}$ reveal a trade-off: higher 
$\lambda$ improves overall segmentation metrics (accuracy, edit score) but 
reduces boundary localization precision. For detailed analysis of this trade-off and metric-specific performance, see Appendix F

\section{Conclusion}\label{sec4}
We propose a Temporal Boundary Distillation Module (TBDM) to enhance temporal boundary localization in surgical action segmentation through knowledge distillation. TBDM distills boundary-aware knowledge from dedicated boundary blocks into a lightweight projection layer during training, enabling efficient RGB-only inference without computational overhead. Our approach achieves state-of-the-art performance on RARP-45, matching or exceeding multimodal methods requiring kinematic or optical flow data—a significant practical advantage when auxiliary data is unavailable or proprietary. TBDM demonstrates consistent improvements across multiple models (MS-TCN++, ASFormer, FACT) and datasets (RARP-45, CholecT50), with strong gains in edit score indicating substantial reduction in over-segmentation errors at boundaries. Beyond technical performance, TBDM provides a practical, deployable solution for clinical environments, enabling accurate gesture segmentation from real surgical videos to support downstream applications such as objective skill assessment, workflow optimization, and intraoperative assistance.

\noindent\textbf{Limitations and Future Work.} 
The training process requires additional TBDM blocks and careful tuning of the distillation loss weight. While equal-weight averaging across gesture classes (Section 2.3) proves effective (Table 3), frequency-weighted aggregation could address extreme class imbalance. Future work could explore: (1) integration with surgical foundation models, (2) adaptive class-aware weighting mechanisms, (3) evaluation on general action segmentation datasets to assess broader applicability, and (4) extension to hierarchical surgical workflow analysis.

\section{Statements and Declarations}\label{sec5}

\noindent\textbf{Competing Interests.}
The authors have no competing interests to declare that are relevant to the content of this article.

\noindent\textbf{Funding}
This work has been supported by the French government through the 3IA Côte d'Azur Investments in the project managed by the National Research Agency (ANR) with the reference number ANR-23-IACL-0001. Further support was provided with computer resources by GENCI at CINES/IDRIS thanks to the grant 2025-A0180315107 on the supercomputer Jean Zay's V100/A100 Partition.

\noindent\textbf{Ethics Approval.}
Not applicable. This study used only publicly available de-identified datasets.

\noindent\textbf{Consent to Participate.}
Not applicable.

\noindent\textbf{Consent for Publication.}
Not applicable.

\noindent\textbf{Data and Code Availability}
The RARP-45 and CholecT50 datasets are publicly available upon request from their respective creators. Code is publicly available at \url{https://github.com/ezemsuraekmekci/TBDM-Surgical-Gesture-Segmentation}.

% Bibliography style is set by the sn-mathphys-num class option (do not set it again here).
\bibliography{references}

\end{document}